\documentclass{article}
\usepackage{xcolor}
\usepackage[preprint]{corl_2026}
\usepackage[T1]{fontenc}
\usepackage[utf8]{inputenc}

\usepackage{amsmath,amssymb,booktabs,array,longtable,graphicx}
\usepackage{tikz,microtype}
\usetikzlibrary{arrows.meta,positioning,fit,calc,backgrounds}
\definecolor{routeblue}{HTML}{0072B2}
\definecolor{routeorange}{HTML}{D55E00}
\definecolor{routegreen}{HTML}{009E73}
\newcommand{\sg}{\operatorname{sg}}
\newcommand{\LN}{\operatorname{LN}}
\newcommand{\E}{\mathbb{E}}
\newcommand{\vae}{\mathrm{VAE}}
\newcommand{\dino}{\mathrm{DINO}}
\newcommand{\ours}{HA-WAM}
\title{HA-WAM: Hierarchical and Asymmetric\\Representation Supervision for\\V-JEPA World--Action Models}
\author{
  Xian Wu \quad Minghui Kung \quad Xuehang Yang \quad Liulong Ma\thanks{Corresponding author.}\\
  Automotive New Technology Research Institute, BYD Company Limited\\
  \texttt{wuxian7x@gmail.com} \quad \texttt{gong.minhui@byd.com}\\
  \texttt{yang.xuehang@byd.com} \quad \texttt{liulongma@outlook.com}
}
\begin{document}
\maketitle
\begin{abstract}
World--action models (WAMs) built on native V-JEPA latents predict future visual states in a pretrained predictive representation space and couple these predictions to action generation, without pixel-level reconstruction. The representation space, however, is fixed by upstream self-supervised pretraining, and whether downstream training should supplement it with complementary visual information---and where such information should enter---remains open. We study training-only auxiliary supervision from frozen VAE and DINO teachers in a native V-JEPA WAM, guided by two design principles: reconstruction-trained and discriminative teachers suit different predictor depths (hierarchical supervision), and global versus close-range cameras suit different teachers (asymmetric supervision). Depth scans and routing comparisons validate the resulting design. We therefore propose \ours{} (Hierarchical--Asymmetric supervision): VAE supervision on head-view future queries at a shallow block, DINO supervision on wrist-view queries at an intermediate block, and random camera dropout, which withholds one camera's input while still supervising that view's future features, intended to encourage cross-view completion over view-specific shortcuts. On the LIBERO-Plus robustness benchmark, \ours{} substantially improves success rate over the native baseline and surpasses reported scores of related WAMs and VLA baselines trained under comparable from-scratch regimes. All auxiliary teachers and heads are discarded at inference, leaving the deployed policy unchanged.
\end{abstract}
\section{Introduction}
\label{sec:intro}
World--action models (WAMs) couple prediction of future visual states with robot action generation. A prominent route builds on video generative models: observations are encoded into reconstruction-oriented VAE latents, a pretrained video generator is adapted to predict future latents, and an action model is conditioned on or co-trained with this generative backbone~\cite{ye2026dreamzero,kim2026cosmospolicy,zhu2025unifiedworldmodels,bi2025motus,yuan2026fastwam}. Yet reconstruction-trained latents must preserve texture, illumination, and background detail a controller may not need, while object identity and physical configuration remain entangled with appearance---reconstructing appearance is not identifying action-relevant information. This mismatch raises a design question: \emph{which visual representations should a WAM predict, and where should they enter during training?}
\begin{figure}[t]
\centering
\includegraphics[width=\linewidth]{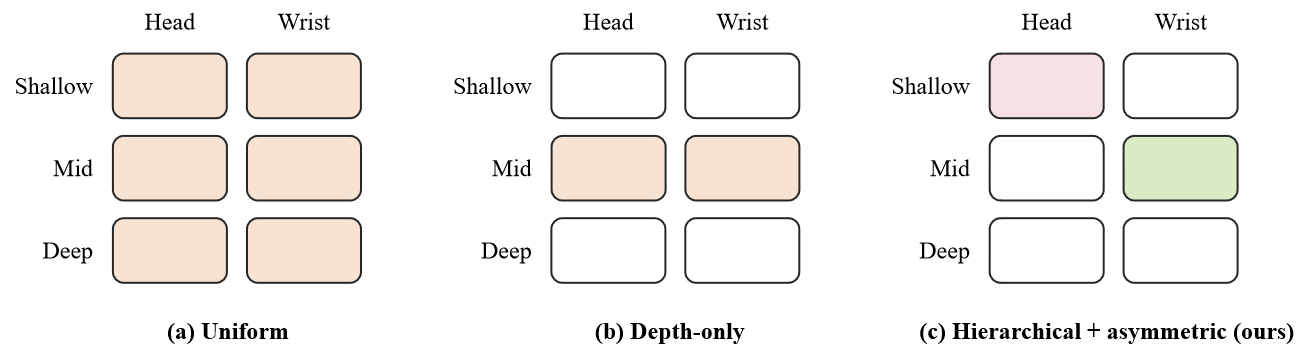}
\caption{Supervision routing paradigms on a depth $\times$ camera-view grid; filled cells mark where auxiliary supervision is attached. (a) Uniform across depths and views. (b) A single depth, uniform over views. (c) \ours{}: hierarchical (teacher-specific depth) plus asymmetric (teacher-specific view). Pink: VAE teacher; green: DINO teacher; light orange: a single teacher applied uniformly.}
\label{fig:paradigms}
\end{figure}

One line of work answers this question by enriching generative WAMs with additional representations. Geometry- and semantics-aware supervision~\cite{ma2026geosemwam,lopetegui2026sawam}, decoupled state factorizations~\cite{xin2026prismwam}, and systematic studies of visual sources and alignment mechanisms~\cite{liu2026r2wam} show that representation choice materially affects downstream control. REPA likewise shows that aligning intermediate diffusion-transformer features to discriminative targets accelerates generative training, i.e., \emph{where} a representation enters matters~\cite{yu2024repa,peebles2023dit}. These studies, however, are built on generative foundations whose latents and objectives remain reconstruction-oriented.

A distinct, native predictive route avoids pixel-level generation altogether. Joint-embedding predictive architectures (JEPAs) learn visual representations by predicting future features in latent space~\cite{assran2023ijepa,bardes2024vjepa,assran2025vjepa2,murlabadia2026vjepa21}. V-JEPA Policy instantiates this route for control: a frozen V-JEPA encoder defines both observation features and future prediction targets, an instruction-conditioned predictor forecasts future latents, and a flow-matching action expert generates actions~\cite{zhang2026vjepapolicy}. Related systems learn compact latent policies or joint-embedding world models on the same principle~\cite{clemente2026lajepa,lin2026jepawam,sun2026vlajepa,zhou2024dinowm,liu2026leapbotwa}. The native route inherits a predictive space suited to control, but that space is fixed by upstream self-supervised pretraining: downstream training leaves open whether complementary visual information---fine-grained appearance and geometry from reconstruction-trained latents, or semantic structure from discriminative features---should further shape the predictor's internal representations. Representation optimization \emph{on} the native route, rather than replacement \emph{of} it, remains underexplored. Prior work already probes supervision routing: JEPA-WAM reports that moving its native transition objective to an intermediate layer reduces success rate~\cite{lin2026jepawam}, and R$^2$-WAM reports that source complementarity is conditional, with depth preferences that are encoder-specific but weak in aggregate on generative streams~\cite{liu2026r2wam}. Whether auxiliary representation supervision on the native route admits a joint depth--view routing rule remains open.

We study this problem with training-only auxiliary supervision. Frozen VAE and DINO teachers supply future-feature targets, and lightweight heads attach these targets to selected hidden states of the predictor, while the native V-JEPA observation encoding, future targets, and action interface are retained. The routing of supervision follows two design principles, each grounded in representation-learning literature rather than assumed as a verified mechanism. \emph{H1 (depth--teacher compatibility):} reconstruction-trained VAE latents preserve low-level appearance and geometry, matching shallow predictor states that retain fine-grained spatial detail, whereas discriminative DINO features carry object- and part-level semantics, matching non-shallow states that abstract semantics~\cite{yu2024repa,oquab2024dinov2,caron2021dino,he2022mae,liu2026r2wam}. \emph{H2 (view--teacher compatibility):} the head camera supplies global workspace context, for which appearance/geometry grounding is most valuable, whereas the wrist camera observes the close-range manipulation region, for which object-level semantic grounding is most valuable; hence VAE should supervise the head view and DINO the wrist view~\cite{zhao2023aloha,gu2026arps}. Together, H1 and H2 predict the routed supervision of \ours{} (Hierarchical--Asymmetric supervision): VAE supervision on head-view future queries at a shallow block, and DINO supervision on wrist-view queries at an intermediate block; Figure~\ref{fig:paradigms} contrasts this routing with uniform and depth-only alternatives. \ours{} additionally applies random camera dropout, which sets one camera's input clip to zero with a small probability during training while the auxiliary objective still requires completing that view's future features from the remaining view.

On LIBERO-Plus~\cite{fei2025liberoplus}, a robustness benchmark of perturbed manipulation tasks, experiments validate the resulting design: the depth scan and routing comparisons are consistent with H1 and H2, and the asymmetric head/wrist assignment leads the dual-teacher routings tested. \ours{} consistently improves success rate over the native baseline and surpasses reported scores of related WAMs and VLA baselines trained under comparable from-scratch regimes, and the auxiliary loss weight exhibits a pronounced interior optimum. Because all teachers and heads are discarded at inference, these gains incur no change to the deployed policy. Our contributions are:
\begin{itemize}
\item We formulate hierarchical and asymmetric auxiliary supervision for native V-JEPA WAMs: training-only VAE/DINO targets attached to future-query states at selected predictor blocks and camera views, combined with random camera dropout, preserving the native predictive interface and inference path.
\item We validate the routing design with both-view depth scans and dual-teacher routing comparisons: the asymmetric head/wrist assignment reaches 81.7\%, above the 79.1--81.3\% range of all other dual-teacher routings tested, indicating that the assignment of teachers to depths and views---not merely their presence---accounts for the result.
\item We validate a complete deployment-free recipe on LIBERO-Plus under the full evaluation protocol and characterize auxiliary loss-weight sensitivity.
\end{itemize}
\section{Related Work}
\label{sec:related}

\paragraph{World--action models.}
WAMs transfer video-prediction capabilities to control. Generative-foundation systems adapt large video models to jointly produce future observations and actions, or to condition action generation on imagined futures~\cite{ye2026dreamzero,kim2026cosmospolicy,zhu2025unifiedworldmodels,bi2025motus}. Fast-WAM shows that test-time future imagination can be removed while retaining training-time future modeling~\cite{yuan2026fastwam}, separating the supervision benefit from deployment computation. On the action side, these systems build on diffusion- and flow-based visuomotor policies~\cite{chi2023diffusionpolicy,black2024pi0,black2025pi05}. A native predictive foundation instead builds on JEPA-style latent prediction~\cite{assran2023ijepa,bardes2024vjepa,assran2025vjepa2,murlabadia2026vjepa21}: V-JEPA Policy trains an instruction-conditioned future-latent predictor and a flow-matching action expert on frozen V-JEPA features~\cite{zhang2026vjepapolicy}; JEPA-WAM couples action generation to spatially structured joint current--future targets and examines intermediate versus final-layer supervision~\cite{lin2026jepawam}; VLA-JEPA uses JEPA-style video pretraining before action-head fine-tuning~\cite{sun2026vlajepa}; DINO-WM and LeapBot-WA plan or anchor actions on pretrained visual features~\cite{zhou2024dinowm,liu2026leapbotwa}. PSG-JEPA grounds predictive latents in proprioceptive state, showing that forward prediction alone need not supply all control-relevant structure~\cite{yan2026psgjepa}. Our work belongs to the native predictive family and keeps its interface intact; the question we add is how complementary representations should supervise its internal states during downstream training.

\paragraph{Representation optimization for WAMs.}
Several works enrich generative WAMs with structured supervision. GeoSem-WAM adds future geometry and semantic objectives with auxiliary heads that fuse intermediate features from multiple transformer blocks~\cite{ma2026geosemwam}; SA-WAM models geometric latents via diffusion with a frozen VAE~\cite{lopetegui2026sawam}; PrismWAM decouples semantic goal prediction, physical depth rollout, and action generation~\cite{xin2026prismwam}. Most closely related, R$^2$-WAM systematically studies visual sources, integration mechanisms, and REPA-style alignment depth and weight in generative-latent WAMs: complementary gains depend on overlap between pretraining objectives, and alignment depth matters little in aggregate although individual encoders show preferences~\cite{liu2026r2wam}. In generative modeling, REPA aligns intermediate diffusion-transformer features to discriminative visual features~\cite{yu2024repa}. On the native predictive side, JEPA-WAM examines where its joint current--future transition objective should be supervised and finds that relocating it to an intermediate predictor layer reduces success, favoring final-layer supervision of the native target~\cite{lin2026jepawam}; ARPS instead compresses intermediate video features into a compact, horizon-conditioned predictive interface, selecting action-relevant information rather than preserving all visual detail~\cite{gu2026arps}.

Our work adds a routing dimension that these studies leave open. All of them supervise cameras uniformly; none treats the camera view as a routing axis. We attach heterogeneous auxiliary teachers to \emph{future-query} hidden states at jointly selected depths and views on a native V-JEPA foundation, keeping the native prediction objective at the final layer and never replacing the backbone with a teacher. This distinguishes our positive shallow/non-shallow auxiliary results (Section~\ref{sec:routing}) from JEPA-WAM's negative intermediate relocation, suggesting that the object of supervision---auxiliary representation diversity versus the native prediction target---may explain whether intermediate-depth supervision helps. Relative to R$^2$-WAM's source-level conditionality, we show that on the native route depth preferences are teacher-specific and view-dependent, and that an asymmetric assignment can exploit them.

\section{Method}
\label{sec:method}

\subsection{Preliminaries: a native V-JEPA world--action model}
\label{sec:prelim}
We build on the native predictive WAM of V-JEPA Policy~\cite{zhang2026vjepapolicy}. A demonstration provides RGB frames from two views $v\in\{h,w\}$ (head and wrist), proprioceptive state $s$, a language instruction $g$, and an action chunk $a\in\mathbb{R}^{H_a\times d_a}$. A frozen V-JEPA 2.1 ViT-L/16 encoder $E_J$~\cite{murlabadia2026vjepa21} defines the native visual space. Context tokens $Z_c$ are encoded with future positions masked before the encoder blocks; future targets $Z_q$ are selected from a full-clip encoding and layer-normalized. Both are V-JEPA features: observation encoding and the prediction target share one pretrained predictive space (\emph{native}).

An instruction- and state-conditioned predictor $P_\theta$ with $L$ transformer blocks of hidden width $d$ jointly processes projected context tokens and learnable future queries. Each block applies bidirectional self-attention over context and query tokens across views and time, cross-attention to language/state conditions, and a feed-forward network. Let $H^\ell$ denote the hidden states after block $\ell$, split into context and future-query parts $H_c^\ell,H_q^\ell$. A final projection $W_{\mathrm{out}}$ produces the native prediction, supervised by an L1 loss on normalized V-JEPA targets:
\begin{equation}
\widehat Z_q=W_{\mathrm{out}}\LN(H_q^{L}),\qquad
\mathcal L_W=\E\left[\frac{1}{|\Omega_W|}\sum_{i\in\Omega_W}\frac{1}{d_J}\big\|\widehat Z_{q,i}-\sg(Z_{q,i})\big\|_1\right],
\label{eq:world}
\end{equation}
where $\Omega_W$ indexes the future tokens included in the world loss, $d_J$ is the V-JEPA feature width, and $\sg$ denotes stop-gradient. A flow-matching action expert~\cite{lipman2023flowmatching} $u_\phi$ is conditioned on per-block \emph{pre-block} context keys/values $\mathcal C_\theta=\{K_c^\ell,V_c^\ell\}_{\ell=1}^{L}$ computed from normalized block inputs, with rotary position embeddings on keys. Action tokens attend jointly to context and action tokens; predictor tokens never attend to action tokens. With $\epsilon\sim\mathcal N(0,I)$ and interpolation time $\tau$ drawn from a skewed prior on $[0,1]$ (Appendix~\ref{app:impl}), conditional flow matching trains
\begin{equation}
 a_\tau=(1-\tau)\epsilon+\tau a,\qquad
 \mathcal L_A=\E\left[\frac{\sum_{b,t}m_{bt}\,\|\widehat u_{bt}-(a_b-\epsilon_b)_t\|_2^2/d_a}{\max(1,\sum_{b,t}m_{bt})}\right],
\label{eq:action}
\end{equation}
where $\widehat u_b=u_\phi(a_{\tau_b},\tau_b;\mathcal C_{\theta,b},g_b,s_b)$ and $m_{bt}$ masks padded action steps. The native objective is $\mathcal L_0=\mathcal L_W+\lambda_A\mathcal L_A$; action gradients also shape the predictor through $\mathcal C_\theta$. At inference the predictor runs once, its context K/V interface is cached, and the action expert integrates the flow from noise with a fixed-step Euler solver. No future image is ever decoded.
\begin{figure}[t]
\centering
\includegraphics[width=\linewidth]{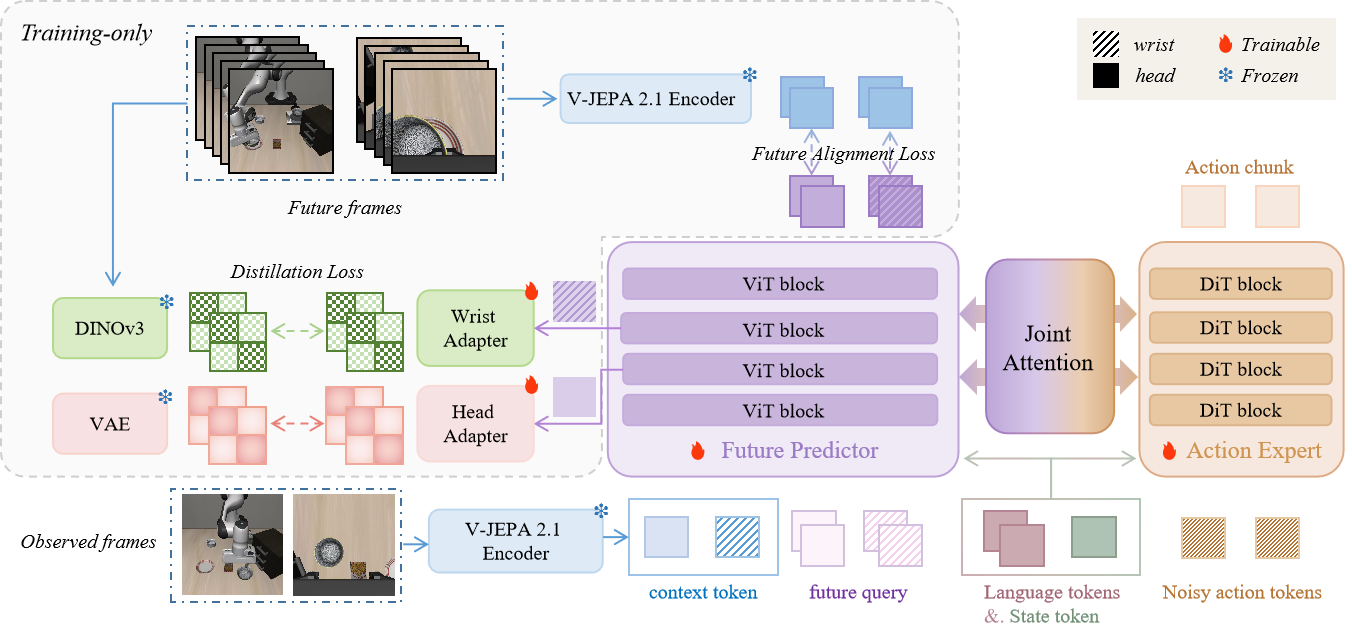}
\caption{Architecture of \ours{}. A frozen V-JEPA 2.1 encoder embeds observed frames into context tokens and future targets; the trainable future predictor (ViT blocks) processes context tokens together with learnable future queries, and a joint-attention interface conditions the flow-matching action expert (DiT blocks). The dashed training-only branch adds frozen DINOv3 and VAE teachers, whose future features are regressed by wrist/head adapters at selected predictor depths (distillation loss), alongside the native future-alignment loss. Teachers and adapters are removed at inference.}
\label{fig:architecture}
\end{figure}

\subsection{Hierarchical supervision: teacher--depth routing}
\label{sec:depthmethod}
\paragraph{Teachers.}
We introduce two frozen teachers solely as training-time target providers: (i) the encoder of the Wan2.2 VAE~\cite{kingma2013vae,wan2025wan}, a reconstruction-trained video autoencoder with spatio-temporally compressed latents of width $C_{\vae}$; and (ii) DINOv3 ViT-L/16~\cite{simeoni2025dinov3}, the latest generation of discriminatively trained DINO features~\cite{oquab2024dinov2}, with patch features of width $C_{\dino}$. The VAE targets are deterministic posterior means normalized by fixed channel statistics---no sampling, decoding, or KL term. DINO targets use the future tubelet endpoints; the VAE encodes the full teacher clip and discards its context latent. Both teachers yield per-view future feature grids aligned with the predictor's $T$ future latent steps, with $P$ patches per view. The two teachers embody complementary inductive biases: compact appearance/geometry preserved for reconstruction~\cite{rombach2022ldm}, versus semantic structure learned discriminatively~\cite{caron2021dino}; reconstruction-oriented pretraining exposes less linearly-readable semantics than discriminative objectives~\cite{he2022mae}. We do not assume a pure geometry/semantics partition.

\paragraph{Depth routing.}
Transformer blocks at different depths carry different types of information~\cite{zeiler2014visualizing,alain2016probes}: aligning intermediate diffusion features to discriminative targets accelerates generative training~\cite{yu2024repa}, supervision depth interacts with the visual source in generative WAMs~\cite{liu2026r2wam}, and frozen teachers with distinct pretraining biases expose different action-readable structure~\cite{gu2026arps}. \emph{H1} applies an analogous structure to the predictor: shallow blocks retain fine-grained appearance and spatial detail compatible with reconstruction-trained VAE latents, while non-shallow blocks carry more abstract, semantic content compatible with DINO features. Section~\ref{sec:routing} tests H1 with layer scans. Crucially, we attach auxiliary teachers at selected depths while keeping the native V-JEPA objective at the final layer: JEPA-WAM relocates its native transition objective to an intermediate layer and loses accuracy~\cite{lin2026jepawam}, so intermediate-depth supervision is applied here to representation-diversity signals rather than to the prediction target itself.

Formally, a supervision \emph{route} is a tuple
\begin{equation}
 r=(k_r,\ell_r,S_r,f_r,\lambda_r),\qquad k_r\in\{\vae,\dino\},\quad S_r\subseteq\{h,w\},
\label{eq:route}
\end{equation}
specifying the teacher, the predictor depth, the supervised views, the head, and the loss weight; a route set $\mathcal R$ defines a configuration. Routing here is a fixed specification selected by our routing scans, not a learned or input-dependent gating module. Every head takes \emph{future-query} hidden states $H_q^{\ell_r}$---the predicted future positions, not context positions---after the completed block $\ell_r$, before final normalization; we call this the \emph{target} supervision mode. Context states summarize observed evidence, whereas future-query states carry the prediction itself---the native world loss acts on exactly these states. Since the teachers also describe the future, supervising future-query states aligns auxiliary and native objectives on the same token roles, making each head an intermediate prediction head that shapes the representations responsible for forecasting; through bidirectional context--query attention, these shaped predictions then inform the context keys/values used by the action expert. We fix this mode by design; no context-mode ablation is reported. The default head applies LayerNorm followed by a two-layer GELU MLP of hidden width $d_h$ ($d\to d_h\to C_{k_r}$), with zero-initialized final layer. Layer indices always refer to completed predictor blocks, not the frozen encoder or the action expert.

Let $\Omega_r=S_r\times\{1,\ldots,T\}\times\{1,\ldots,P\}$ index the selected future view/time/patch positions. The route loss is
\begin{equation}
 \mathcal L_r=\E\left[\frac{1}{|\Omega_r|}\sum_{i\in\Omega_r}
 \delta_{k_r}\!\big(\widehat Y_{r,i},\sg(Y_{k_r,i})\big)\right],\quad
 \begin{cases}
 \delta_{\vae}(x,y)=\|x-y\|_1/C_{\vae},\\
 \delta_{\dino}(x,y)=1-\cos(x,y),
 \end{cases}
\label{eq:aux}
\end{equation}
where $\widehat Y_r=f_r(H_q^{\ell_r}|_{\Omega_r})$ and $Y_{k_r}$ are teacher targets at the same positions. The joint objective adds routes to the native losses:
\begin{equation}
 \mathcal L=\mathcal L_W+\lambda_A\mathcal L_A+
 \sum_{r\in\mathcal R}\lambda_r\mathcal L_r .
 \label{eq:total}
\end{equation}
Routes are summed, not averaged; within a route, losses are averaged over supervised elements. All routes share a weight $\lambda$ (i.e., $\lambda_r=\lambda$; Section~\ref{sec:weight}). The native loss $\mathcal L_W$ is retained throughout: auxiliary targets shape hidden representations rather than replace the predictive foundation.

\subsection{Asymmetric supervision: teacher--view routing}
\label{sec:viewmethod}
A head camera observes the global scene; a wrist camera observes the close-range manipulation region. The two views differ in spatial extent, object scale, and the granularity of information they contribute to control. \emph{H2} holds that this granularity difference makes teachers view-selective: the head view's global workspace context benefits most from appearance/geometry grounding (VAE), whereas the wrist view's close-range manipulation region benefits most from object-level semantic grounding (DINO)~\cite{zhao2023aloha,gu2026arps}. A symmetric route supervises both views ($S_r=\{h,w\}$); a view-asymmetric configuration assigns different teachers to different cameras. Instantiating H1 and H2 together gives our routed configuration
\begin{equation}
 \mathcal R^{*}=\big\{(\vae,\ell_s,\{h\},f_1,\lambda),\;(\dino,\ell_m,\{w\},f_2,\lambda)\big\},
\label{eq:routestar}
\end{equation}
i.e., VAE targets on head-view queries at a shallow depth $\ell_s$ and DINO targets on wrist-view queries at an intermediate depth $\ell_m$, both with the default target-mode head; the selected depths and weight are reported in Section~\ref{sec:routing} and Appendix~\ref{app:impl}. One head is shared across the selected views of a route. Because the predictor mixes views through full self-attention, view routing selects \emph{supervised positions} rather than isolated computation branches: gradients from a wrist-supervised route still reach head-view representations through shared parameters and cross-view attention, and vice versa. Changing $S_r$ changes neither the cameras available to the policy nor the action-conditioning interface. Section~\ref{sec:routing} tests H2 by comparing symmetric, swapped, and same-view assignments.

\subsection{Random camera dropout}
\label{sec:dropout}
For robustness, we set one randomly chosen camera's normalized input clip to zero with probability $p$ per sample (a mid-gray input). The native world loss excludes the dropped view's future tokens. The auxiliary teacher targets, however, are computed from clean frames and are \emph{not} masked, so on dropped samples the auxiliary objective still requires completing the dropped view's future features from the remaining view. Whether this yields cross-view transferable representations is an intended effect, not a measured one. $p$ is a fixed default (Table~\ref{tab:components} gives the $p=0$ endpoint); intermediate values are unexplored. Dropout is training-only; inference is unchanged. Together, the routed supervision and camera dropout constitute \ours{}.

\subsection{Deployment}
\label{sec:deployment}
Auxiliary teachers and heads are never instantiated at serving: the deployed model consists of the frozen V-JEPA encoder, the predictor (including future queries), and the action expert. The supervision scheme adds training-time computation but no architectural change or additional forward pass at deployment.
\section{Experiments}
\label{sec:exp}

\subsection{Setup}
\label{sec:setup}
\paragraph{Training.} We train on the official LIBERO demonstrations~\cite{liu2023libero} (four suites: Spatial, Object, Goal, Long), merged for joint training, with two camera views (head and wrist). The visual backbone is a frozen V-JEPA 2.1 ViT-L/16~\cite{murlabadia2026vjepa21} and instructions are encoded by a frozen T5 encoder; the predictor and the flow-matching action expert are trained jointly from scratch. We train for 21{,}360 steps with global batch 128. Auxiliary routes use the default head and loss weight of Section~\ref{sec:depthmethod} unless noted. The depth axis is instantiated by three representative taps of the $L=24$-block predictor---shallow (block 6), intermediate (block 12), deep (block 18)---and the routed configuration takes $\ell_s=6$ (VAE, head) and $\ell_m=12$ (DINO, wrist). Network sizes, optimizer, schedule, and all remaining hyperparameters are given in Appendix~\ref{app:impl} (Table~\ref{tab:hparams}).

\paragraph{Evaluation protocols.} LIBERO-Plus~\cite{fei2025liberoplus} perturbs LIBERO tasks along seven factors---camera viewpoint, robot initial state, language instruction, lighting, background texture, sensor noise, and object layout---for a total of 10{,}030 test cases across the four suites. Policies trained on LIBERO are evaluated without further fine-tuning, one episode per task. We use two protocols:
\begin{itemize}
\item \emph{Full protocol}: all 10{,}030 cases; success is pooled over all episodes. Used for the headline comparison with prior work (Table~\ref{tab:external}).
\item \emph{Stratified subsample protocol}: for efficient ablation screening, we select a deterministic 20\% subset that preserves the benchmark composition. Within each suite and perturbation category containing $N$ tasks, we select $k=\max(1,\operatorname{round}(0.2N))$ tasks at evenly spaced indices over the sorted task list, and concatenate the selections across suites and categories. This reduces rollout cost roughly fivefold while keeping every suite-category stratum represented.
\end{itemize}
The subsample closely tracks the full protocol: for our best configuration, the subsample estimate is 82.1\% versus 81.9\% under full evaluation, a gap of 0.2 points. At roughly one fifth of the benchmark, binomial standard errors are about one point overall and several points per category, so 1--3 point ablation gaps lie at evaluation-noise scale; ablation rankings are screening evidence, with full-protocol confirmation of individual ablations outstanding. Unless explicitly noted, all ablation tables below use the subsample protocol. The \emph{native baseline} is the identical WAM trained without any auxiliary route.

\subsection{Comparison with prior work}
\label{sec:comparison}
Table~\ref{tab:external} compares our method under the \emph{full} protocol with published LIBERO-Plus results, including per-category scores. Our configuration reaches 81.9\% overall, exceeding the from-scratch native baseline V-JEPA Policy (79.3\%), JEPA-WAM (79.2\%), VLA-JEPA (79.5\%), Fast-WAM (51.5\%), and the VLA reference $\pi_0$ (53.6\%). Against the closest native predecessor (V-JEPA Policy, from scratch), we improve six of seven perturbation categories, largest on robot initial state ($+5.8$), background ($+8.3$), and noise ($+2.6$)---the appearance axes auxiliary supervision targets. JEPA-WAM and VLA-JEPA retain advantages on individual axes (camera viewpoint, and language/layout, respectively), indicating complementary strengths rather than uniform dominance. All methods in Table~\ref{tab:external} are trained from scratch on LIBERO demonstrations; published scores are literature-reported under each method's own protocol~\cite{zhang2026vjepapolicy,zhang2026wamrobustness} and serve as contextual comparisons rather than controlled reruns. The pretrained-predictor variant of V-JEPA Policy (91.5\%) uses large-scale action-free pretraining~\cite{zhang2026vjepapolicy} and represents a different training regime, listed for reference.

\paragraph{Residual failure profile.}
Under the full protocol, our success rate is lowest under language-instruction (66.5\%) and camera-viewpoint (71.1\%) perturbations and highest under lighting (95.2\%) and sensor noise (90.4\%): the recipe's gains concentrate on appearance-related axes, while instruction grounding and viewpoint invariance remain the dominant residual weaknesses. An episode-level failure taxonomy is left to future work.

\begin{table}[t]
\centering
\caption{LIBERO-Plus success rates (\%) under the full benchmark. Our row uses the full 10{,}030-case protocol with the complete recipe of Section~\ref{sec:components}. Best per column in bold.}
\label{tab:external}
{
\footnotesize\setlength{\tabcolsep}{3pt}
\begin{tabular}{@{}lrrrrrrrr@{}}
\toprule
Method & Camera & Robot & Language & Light & Backgr. & Noise & Layout & Overall $\uparrow$ \\
\midrule
Fast-WAM~\cite{yuan2026fastwam} & 16.4 & 44.5 & 68.9 & 78.2 & 53.7 & 37.7 & 60.7 & 51.5 \\
JEPA-WAM~\cite{lin2026jepawam} & \textbf{79.2} & 59.2 & 68.2 & 93.3 & \textbf{94.6} & 83.6 & 76.1 & 79.2 \\
V-JEPA Policy (scratch)~\cite{zhang2026vjepapolicy} & 70.0 & 80.7 & 64.9 & \textbf{97.2} & 80.0 & 87.8 & 79.1 & 79.3 \\
VLA-JEPA~\cite{sun2026vlajepa} & 63.3 & 67.1 & \textbf{85.4} & 95.6 & 93.6 & 66.3 & \textbf{85.1} & 79.5 \\
\midrule
$\pi_0$ (VLA reference)~\cite{black2024pi0} & 13.8 & 6.0 & 58.8 & 85.0 & 81.4 & 79.0 & 68.9 & 53.6 \\
\midrule
Ours & 71.1 & \textbf{86.5} & 66.5 & 95.2 & 88.3 & \textbf{90.4} & 80.6 & \textbf{81.9} \\
\bottomrule
\end{tabular}}
\end{table}

\subsection{Component ablation}
\label{sec:components}
Table~\ref{tab:components} isolates each component (subsample protocol). Adding VAE supervision on head-view queries at block 6 alone yields a modest overall gain (79.2\%, $+0.8$); DINO supervision on wrist-view queries at block 12 alone is stronger (80.9\%, $+2.5$). Combining the two routes reaches 81.7\% ($+3.3$); adding random camera dropout ($p=0.1$) completes \ours{} at 82.1\% ($+3.7$).

The per-category scores localize the gains. Relative to the baseline, the routed pair improves robustness to background texture ($73.6\to82.4$), sensor noise ($81.9\to90.0$), and robot initial state ($79.4\to84.9$), consistent with complementary appearance and semantic supervision. The VAE-head route, however, is associated with lower camera-viewpoint success ($71.6\to63.4$ for VAE-h-L6 alone; $65.0$ for the routed pair), consistent with shallow appearance supervision on the head view encouraging view-specific shortcuts. Adding camera dropout coincides with a recovery of camera-viewpoint success ($65.0\to70.3$) and an overall gain to 82.1\%.

\begin{table}[t]
\centering
\caption{Component ablation on LIBERO-Plus (\%, stratified subsample protocol). Checkmarks enable VAE-h-L6 supervision, DINO-w-L12 supervision, and camera dropout ($p=0.1$), respectively; the full recipe (last row) is \ours{}. h/w denote head/wrist views; L6/L12 denote predictor blocks. Best per column in bold.}
\label{tab:components}
{
\footnotesize\setlength{\tabcolsep}{3pt}
\begin{tabular}{@{}cccrrrrrrrr@{}}
\toprule
VAE & DINO & Drop. & Camera & Robot & Language & Light & Backgr. & Noise & Layout & Overall $\uparrow$ \\
\midrule
-- & -- & -- & 71.6 & 79.4 & 69.5 & 93.0 & 73.6 & 81.9 & \textbf{82.6} & 78.4 \\
\checkmark & -- & -- & 63.4 & 85.9 & 70.1 & 91.2 & 81.0 & 89.7 & 77.0 & 79.2 \\
-- & \checkmark & -- & \textbf{72.5} & 81.4 & 68.8 & 96.5 & 81.0 & 88.8 & 81.6 & 80.9 \\
\checkmark & \checkmark & -- & 65.0 & 84.9 & \textbf{74.7} & \textbf{97.8} & 82.4 & 90.0 & 82.0 & 81.7 \\
\checkmark & \checkmark & \checkmark & 70.3 & \textbf{86.8} & 67.5 & 96.5 & \textbf{87.5} & \textbf{91.2} & 80.0 & \textbf{82.1} \\
\bottomrule
\end{tabular}}
\end{table}

\subsection{Hierarchical and asymmetric supervision}
\label{sec:routing}
\paragraph{H1 (depth routing): teacher-dependent depth preferences.}
Table~\ref{tab:depth} scans both teachers at the three representative depths defined in Section~\ref{sec:setup}, with \emph{both} views supervised. VAE supervision peaks at block 6 (81.1\%) and drops at blocks 12 and 18 (79.7\% / 80.0\%), whereas DINO supervision peaks at blocks 12 and 18 (80.7\%) and is weakest at block 6. The within-teacher depth spread ($\le 1.4$pt) is modest relative to the evaluation-noise scale (Section~\ref{sec:setup}); we claim consistency with H1, not a sharp depth boundary. This is consistent with H1 (Section~\ref{sec:depthmethod}): reconstruction-trained VAE targets are most compatible with shallow predictor states, while discriminative DINO targets suit non-shallow states. The pattern echoes REPA's intermediate alignment~\cite{yu2024repa} and R$^2$-WAM's depth--source interaction~\cite{liu2026r2wam} on a native foundation; per-category scores are in Appendix~\ref{app:full}.

\begin{table}[t]
\centering
\caption{Both-view depth scan (subsample protocol): LIBERO-Plus success (\%) when a single teacher supervises both views at the given predictor block. Best per teacher in bold. Native baseline: 78.4\%.}
\label{tab:depth}
\footnotesize\setlength{\tabcolsep}{3pt}
\begin{tabular}{@{}lrrr@{}}
\toprule
Teacher & L6 & L12 & L18 \\
\midrule
VAE & \textbf{81.1} & 79.7 & 80.0 \\
DINO & 79.7 & \textbf{80.7} & \textbf{80.7} \\
\bottomrule
\end{tabular}
\end{table}

\paragraph{H2 (view routing): the asymmetric assignment leads.}
Across the six dual-teacher routings explored (Appendix~\ref{app:full}, Table~\ref{tab:routing}), the asymmetric assignment (VAE-head-L6 + DINO-wrist-L12) reaches 81.7\%, the highest of the six. Swapping the cameras at the same depths gives 79.1\%; the other pairings range from 80.0\% to 81.3\%. The asymmetric routing sits above this range, consistent with H2 and the view-granularity reasoning of Section~\ref{sec:viewmethod}; given the 1--3pt noise scale (Section~\ref{sec:setup}), these rankings are suggestive rather than definitive; full-protocol confirmation is next.

\subsection{Auxiliary loss weight}
\label{sec:weight}
Table~\ref{tab:weight} sweeps the shared weight $\lambda$ for the routed pair (VAE-h-L6 + DINO-w-L12). Performance peaks at $\lambda=0.25$ (81.7\%) and degrades on both sides; at $\lambda=1.0$ the success rate (78.3\%) falls below the native baseline. Per-category scores (Appendix~\ref{app:full}) show the degradation at strong weights concentrates in camera-viewpoint robustness (54.1\% at $\lambda=1.0$). Auxiliary supervision thus acts as a moderate regularizer of the predictor's hidden states; over-weighting interferes with the native objectives. We use $\lambda=0.25$ elsewhere.

\begin{table}[t]
\centering
\caption{Shared auxiliary loss weight $\lambda$ for the routed pair (VAE-h-L6 + DINO-w-L12, subsample protocol): LIBERO-Plus success (\%).}
\label{tab:weight}
\footnotesize\setlength{\tabcolsep}{3pt}
\begin{tabular}{@{}lrrrrr@{}}
\toprule
$\lambda$ & 0.05 & 0.1 & 0.25 & 0.5 & 1.0 \\
\midrule
Success $\uparrow$ & 80.1 & 81.2 & \textbf{81.7} & 80.0 & 78.3 \\
\bottomrule
\end{tabular}
\end{table}

\section{Limitations and Conclusion}
\label{sec:limitations}

\paragraph{Limitations.}
\emph{First}, all experiments are in simulation on LIBERO-Plus; real-robot validation remains open. \emph{Second}, ablations are screened on the stratified 20\% subsample: its overall estimate closely matches the full protocol for our best configuration, but per-category estimates are noisier; full-protocol ablation confirmation is outstanding. \emph{Third}, the routing was selected by sweeps on LIBERO-Plus itself, so the reported configuration carries search bias; a held-out split or additional benchmark is needed to confirm transfer; re-select the routing when benchmark or recipe changes. \emph{Fourth}, the two design principles are not independently verified as mechanisms: layer-wise representation content, gradient interactions, and cross-view completion are left to future work. The depth scans and routing comparisons validate the resulting design but do not isolate the underlying cause. \emph{Finally}, the study fixes two cameras, two teachers, one head recipe, and the target mode; dropout is untuned and no failure taxonomy is provided.

\paragraph{Conclusion.}
We presented \ours{}, hierarchical and asymmetric auxiliary supervision for native V-JEPA world--action models. Two design principles guide the routing: reconstruction-trained and discriminative teachers suit different predictor depths, and global-context versus close-manipulation cameras suit different teachers. Instantiating them, \ours{} attaches VAE targets to head-view future queries at a shallow block and DINO targets to wrist-view queries at an intermediate block, with random camera dropout encouraging cross-view completion; all auxiliary components are training-only, leaving the deployed policy unchanged. Depth scans and routing comparisons validate the design: depth preferences are teacher-dependent, the asymmetric head/wrist assignment leads the routings tested, and the auxiliary weight exhibits an interior optimum. Under the full LIBERO-Plus protocol the recipe reaches 81.9\%, above the native baseline and from-scratch WAM/VLA references. Mechanism-level diagnostics, full-protocol confirmation of the ablations, and real-robot validation are the natural next steps.
\clearpage
\bibliography{refs}
\clearpage
\appendix
\section{Implementation Details}
\label{app:impl}

\paragraph{Configuration.}
Table~\ref{tab:hparams} lists the training configuration; the symbols of Section~\ref{sec:method} take these values. Future positions use a shared learnable mask token with per-view embeddings; context and future tokens are ordered time$\to$view$\to$spatial. Training data are the official LIBERO demonstrations~\cite{liu2023libero} across the four suites (Spatial, Object, Goal, Long), merged into a single training set.

\begin{table}[h]
\centering
\caption{Training configuration.}
\label{tab:hparams}
\begin{tabular}{@{}l p{9.8cm}@{}}
\toprule
Item & Value \\
\midrule
Backbones & predictor 24 blocks $\times$ 1024; action expert 24 blocks $\times$ 512 \\
Frozen encoders & V-JEPA 2.1 ViT-L/16 (visual); T5-v1\_1-xxl (text) \\
Views / resolution & head + wrist; $224\times224$ \\
Future layout & 4 latent steps $\times$ 196 patches/view \\
Action chunk & 32 steps; 10-step Euler sampling \\
Optimizer & AdamW, lr $10^{-4}$, wd 0.01, $\beta=(0.9,0.95)$ \\
Schedule & 5\% linear warmup, cosine decay \\
Steps / batch & 21{,}360 / 128 \\
Loss weights & action 1.0; aux 0.25 per route \\
Aux head & 2-layer MLP, hidden 512, zero-initialized output \\
Teacher feature dim & VAE 48; DINO 1024 \\
Routed depths & VAE head block 6; DINO wrist block 12 \\
Camera dropout & $p=0.1$ \\
\bottomrule
\end{tabular}
\end{table}

\paragraph{Flow-matching time distribution.}
With $b\sim\mathrm{Beta}(1.5,1.0)$, the implementation uses $\tilde b=\min(b,0.999)$ and $\tau=(0.999-\tilde b)/0.999$; the network receives the bucket $\lfloor1000\tau\rfloor$ through a sinusoidal embedding and MLP. The interpolation is $x_\tau=(1-\tau)\epsilon+\tau a$ with target velocity $a-\epsilon$.

\paragraph{Teachers.}
DINOv3 ViT-L/16 targets are computed per frame on the four tubelet-endpoint frames $[8,16,24,32]$: inputs are mapped from $[-1,1]$ to $[0,1]$ and normalized with ImageNet statistics; CLS and register tokens are removed, leaving $P$ patch tokens of width $C_{\dino}$ per frame. The Wan2.2 VAE encoder (temporal compression 4, spatial compression 16) encodes all 17 stride-2 frames $[0,2,\ldots,32]$ into five temporal latents; the first (context) latent is discarded. Targets are deterministic posterior means normalized by fixed Wan channel statistics. Both teachers are frozen, in eval mode, under no-grad; teacher weights are not stored in serving checkpoints.

\paragraph{Auxiliary routing mechanics.}
Hidden states are captured after the completed predictor block (before final normalization/projection), re-sorted into context/future order, and split; target-mode heads consume only future-query positions. One head is shared across the selected views of a route. Route losses are averaged over supervised views, future steps, and patches (VAE additionally over channels; DINO uses cosine distance), then summed across routes with weights $\lambda$.

\paragraph{Camera dropout semantics.}
Dropout is applied per sample: with probability $p$, one uniformly chosen view's normalized clip is set to zero (mid-gray). The native world loss excludes the dropped view's future tokens; auxiliary teacher targets are computed from clean frames and are not masked, so auxiliary routes still supervise the dropped view's future features from the remaining context. Dropout is disabled at evaluation.

\paragraph{Evaluation protocol.}
LIBERO-Plus evaluation uses the official benchmark with its generated task manifests and cached instructions: non-language perturbations use canonical task instructions; language perturbations retain rewritten instructions. Policies are served with the frozen encoder, predictor, and action expert only---auxiliary teachers and heads are not instantiated. Episode counts, pooling, and the subsample rule follow Section~\ref{sec:setup}.
\section{Additional Results}
\label{app:full}
All tables in this appendix use the stratified subsample protocol (Section~\ref{sec:setup}) with the default head and weight of Section~\ref{sec:depthmethod}. Overall is pooled success over the selected tasks; best per column in bold.

\begin{table}[h]
\centering
\caption{Dual-teacher routings explored (subsample; alternative assignments, not a complete factorial). @k = predictor block k; first row = \ours{}. Top three rows span 81.3--81.7\%; see Section~\ref{sec:setup} for evaluation-noise context.}
\label{tab:routing}
\footnotesize\setlength{\tabcolsep}{3pt}
\begin{tabular}{@{}llr@{}}
\toprule
VAE route & DINO route & Success $\uparrow$ \\
\midrule
head@6 & wrist@12 & \textbf{81.7} \\
wrist@18 & head@12 & 81.3 \\
wrist@12 & head@12 & 81.3 \\
wrist@6 & wrist@12 & 80.2 \\
head@12 & wrist@12 & 80.0 \\
wrist@6 & head@12 & 79.1 \\
\bottomrule
\end{tabular}
\end{table}\vspace{-2mm}

\begin{table}[h]
\centering
\caption{Both-view depth scan, per-category success (\%); one teacher, both views.}
\label{tab:depthdetail}
{
\footnotesize\setlength{\tabcolsep}{3pt}
\begin{tabular}{@{}lrrrrrrrr@{}}
\toprule
Configuration & Camera & Robot & Language & Light & Backgr. & Noise & Layout & Overall $\uparrow$ \\
\midrule
VAE-L6 & 70.9 & 81.0 & 72.4 & 96.1 & 81.0 & \textbf{89.1} & 81.0 & \textbf{81.1} \\
VAE-L12 & 68.4 & \textbf{82.6} & \textbf{73.7} & 95.2 & 74.1 & 85.9 & 80.7 & 79.7 \\
VAE-L18 & 69.4 & 82.3 & 68.5 & \textbf{97.4} & 76.4 & 86.9 & \textbf{83.0} & 80.0 \\
DINO-L6 & 70.0 & 80.7 & 70.8 & 95.2 & 77.8 & 85.3 & 81.6 & 79.7 \\
DINO-L12 & 69.7 & \textbf{83.0} & 68.5 & 96.1 & \textbf{82.4} & 87.8 & 82.0 & 80.7 \\
DINO-L18 & \textbf{72.8} & 81.4 & 68.5 & \textbf{97.4} & 80.6 & 88.4 & 80.0 & 80.7 \\
\bottomrule
\end{tabular}}
\end{table}\vspace{-2mm}

\begin{table}[h]
\centering
\caption{Routed pair vs.\ single-teacher both-view supervision, per-category success (\%).}
\label{tab:routingdetail}
{
\footnotesize\setlength{\tabcolsep}{3pt}
\begin{tabular}{@{}lrrrrrrrr@{}}
\toprule
Configuration & Camera & Robot & Language & Light & Backgr. & Noise & Layout & Overall $\uparrow$ \\
\midrule
VAE-h-L6 + DINO-w-L12 (ours) & 65.0 & \textbf{84.9} & \textbf{74.7} & \textbf{97.8} & \textbf{82.4} & \textbf{90.0} & \textbf{82.0} & \textbf{81.7} \\
VAE-L6 (both views) & \textbf{70.9} & 81.0 & 72.4 & 96.1 & 81.0 & 89.1 & 81.0 & 81.1 \\
DINO-L12 (both views) & 69.7 & 83.0 & 68.5 & 96.1 & \textbf{82.4} & 87.8 & \textbf{82.0} & 80.7 \\
\bottomrule
\end{tabular}}
\end{table}\vspace{-2mm}

\begin{table}[!h]
\centering
\caption{Loss-weight sweep for the routed pair, per-category success (\%).}
\label{tab:weightdetail}
{
\footnotesize\setlength{\tabcolsep}{3pt}
\begin{tabular}{@{}lrrrrrrrr@{}}
\toprule
$\lambda$ & Camera & Robot & Language & Light & Backgr. & Noise & Layout & Overall $\uparrow$ \\
\midrule
0.05 & 69.4 & 82.3 & 67.9 & \textbf{98.7} & 80.1 & 86.6 & 81.0 & 80.1 \\
0.1 & \textbf{73.8} & 81.4 & 70.1 & 96.5 & 82.9 & 86.9 & 81.3 & 81.2 \\
0.25 & 65.0 & \textbf{84.9} & \textbf{74.7} & 97.8 & 82.4 & \textbf{90.0} & \textbf{82.0} & \textbf{81.7} \\
0.5 & 63.1 & \textbf{84.9} & 70.1 & 97.4 & \textbf{83.3} & 86.6 & 80.7 & 80.0 \\
1.0 & 54.1 & \textbf{84.9} & 71.8 & 96.5 & 81.9 & 85.9 & 79.7 & 78.3 \\
\bottomrule
\end{tabular}}
\end{table}\vspace{-2mm}

\end{document}